\documentclass[a4paper, 10pt, twocolumn, twoside]{article}

\usepackage{ISARC}

\usepackage{lscape}
\usepackage{hologo}

\usepackage{booktabs}
\usepackage{multirow}
\usepackage{array}
\usepackage{tabularx}
\usepackage{xcolor}

\newcolumntype{L}[1]{>{\raggedright\arraybackslash}p{#1}}
\newcolumntype{C}[1]{>{\centering\arraybackslash}p{#1}}

\begin{document}

 % Do not change the following line
\linespread{0.5}

\title{ConRobo-Nav: A Quadruped Robot Navigation System for Construction Sites via End-to-End Reinforcement Learning}

\author{Qi Yin$^{1}$ , Meida Chen$^2$ and Yangming Shi$^3$}

\affiliation{
$^1$Robotics Program, Colorado School of Mines, USA\\
$^2$Institute for Creative Technologies, University of Southern California, USA\\
$^3$Department of Civil and Environmental Engineering \& Robotics Program, Colorado School of Mines, USA\\
}

\email{
\href{mailto:e.author1@aa.bb.edu}{qi\_yin@mines.edu}, 
\href{mailto:e.author1@aa.bb.edu}{mechen@ict.usc.edu},
\href{mailto:e.author1@aa.bb.edu}{yangming.shi@mines.edu},
}

% Do not change the following three lines
\maketitle 
\thispagestyle{fancy} 
\pagestyle{fancy}

\begin{abstract}
The construction industry is facing a severe labor shortage, and robotic automation systems are increasingly being deployed to support construction tasks. However, most existing robotic navigation systems in construction environments rely on manually designed modular pipelines, where each component is developed independently. Errors introduced by earlier modules are difficult to compensate for in subsequent modules, which ultimately degrades overall navigation performance. In this paper, we propose a perception-to-command end-to-end navigation framework for quadruped robots on complex construction sites that directly maps camera observations to a navigation policy. The framework is trained using a two-stage reinforcement learning approach. In the first stage, a low-level locomotion controller is trained to achieve robust traversal over rough construction terrains. In the second stage, a high-level controller is trained using only visual inputs to output velocity commands that guide the pretrained locomotion controller for goal-directed navigation and obstacle avoidance. We compared our end-to-end navigation system with a modular baseline and our proposed method improved the success rate from 67.00\% to 76.50\%.
\end{abstract}


\section{Introduction}
\label{sec:Introduction}

The construction industry is currently facing a serious labor shortage. According to a workforce survey conducted by the Associated General Contractors of America and NCCER \cite{agc2025workforce}, 88 percent of firms reported having open positions and difficulty in filling them, indicting that the industry is experiencing severe workforce shortages. This issue has led to common project delays across many construction projects.

\begin{figure}[!htb]
    \centering
    \includegraphics[width=0.45\textwidth]{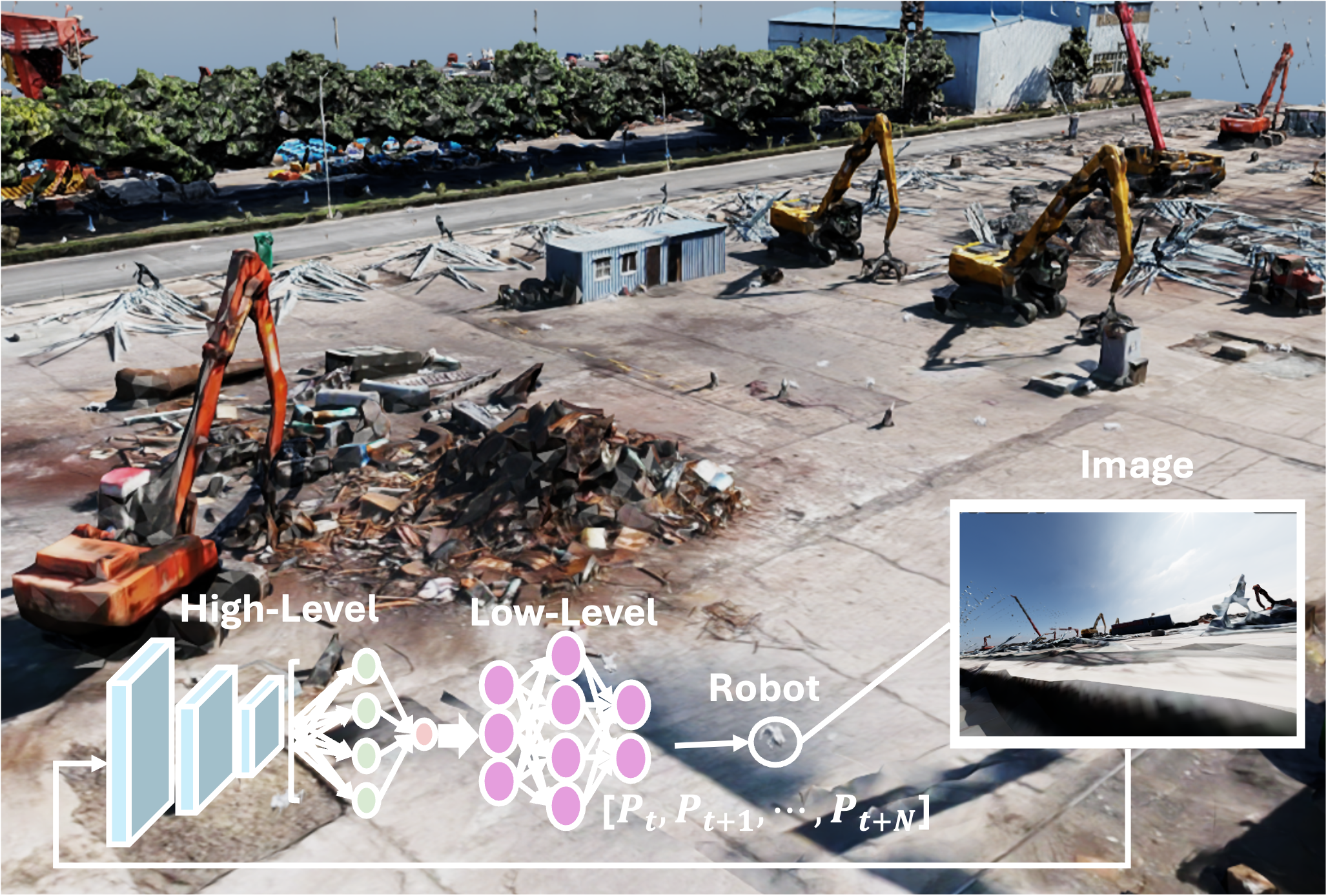}
    \caption{Construction environments often contained irregularly shaped obstacles with dense spatial distribution, which posed significant challenges for robot navigation. We proposed an end-to-end navigation framework for quadruped robots in construction environments. The framework was trained via a two-stage reinforcement learning process in simulation scenarios built from real construction data. It enabled the quadruped robot to perform goal-directed navigation and obstacle avoidance on construction sites using only camera inputs.}
    \label{fig_1}
\end{figure}

To address this issue, various robotic systems have been introduced in the construction industry to supplement the limited workforce. For spacing inspection tasks, mobile robots equipped with LiDAR scanners or cameras are used to collect data and monitor construction progress \cite{HU2025105949,HALDER2023105814,10.1007/978-981-15-9460-1_18}. For material transportation tasks, robots rely on navigation systems to deliver construction materials \cite{doi:10.1061/(ASCE)CP.1943-5487.0000946, WANG2025103645}. For construction operations, fixed robotic arms or mobile robots with manipulators are used to perform specific tasks, such as on-site assembly \cite{YANG2026106669} and masonry work \cite{DUBALLET201941}. However, navigation in complex construction environments remains highly challenging, and many deployed systems rely on manual operation for robot navigation in complex environments \cite{HALDER2023105814}. This limitation has motivated a growing body of research toward the development of semi and fully autonomous navigation systems to support robots in performing construction tasks \cite{HU2025105949,CHEN2025105930}. For instance, Hu et al. \cite{HU2025105949} proposed a semantic navigation approach for indoor environment quality inspection. Chen et al. \cite{CHEN2025105930} used a 4D Building Information Model to generate a navigation map for robotic pose initialization and path planning. % \begin{figure}[!htb]
%     \centering
%     \includegraphics[width=0.48\textwidth]{figure/Leading.png}
%     \caption{Construction environments often contained irregularly shaped obstacles with dense spatial distribution, which posed significant challenges for robot navigation. We proposed an end-to-end navigation framework for quadruped robots in construction environments. The framework was trained via a two-stage reinforcement learning process in simulation scenarios built from real construction data. It enabled the quadruped robot to perform goal-directed navigation and obstacle avoidance on construction sites using only camera inputs.}
%     \label{fig_1}
% \end{figure}

Nevertheless, these navigation systems rely on multiple manually designed modules, such as perception modules and planning modules \cite{yin5907605navigation, 9857409}. Perception modules often introduce different types of errors, including localization errors that lead to measurement distortion and drift \cite{wang2017stereo,10.1109/ICRA46639.2022.9812347}, as well as mapping errors caused by feature loss and image distortion \cite{Matsuki:Murai:etal:CVPR2024}. Perception modules and subsequent path planning modules are often designed independently. As a result, path-planning modules cannot effectively account for or correct perception errors, which ultimately degrade navigation performance.

To overcome these challenges discussed above, we proposed a perception-to-command end-to-end navigation framework for quadruped robots in construction environments, as shown in Fig \ref{fig_1}.The end-to-end learning-based navigation systems directly map camera sensory inputs to navigation policies via two-stage reinforcement learning training. The end-to-end design integrated perception and planning within a single learned policy network, reducing reliance on separate modules and improving policy robustness to perception errors. 

In particular, we implemented the proposed framework through a two-stage reinforcement learning training process. Firstly, a low-level controller for the quadruped robot was trained using reinforcement learning. We adopted a multi-layer perceptron (MLP) network with a terrain curriculum to learn locomotion control. The trained low-level controller enabled the quadruped robot to adapt to complex construction terrains. In addition, we trained a high-level controller using a convolutional neural network (CNN)-based architecture. The high-level controller relied only on camera inputs and output velocity commands to guide the low-level controller, enabling autonomous navigation and obstacle avoidance in construction environments. To ensure that robot initial states were valid and safe during training, we designed a selection method based on relative height maps and occupancy maps. All training was conducted in the Isaac Lab using a simulated environment constructed based on real construction data. The main contributions are as follows:

\begin{itemize}
\item
We proposed a perception-to-command end-to-end navigation framework for quadruped robots in construction environments, implemented via two-stage reinforcement learning. 
\item
We proposed an initial state selection method for quadruped robots based on relative height maps and occupancy maps to ensure valid and stable training in complex construction environments.
\item 
We constructed a simulation environment in Isaac Lab using real construction data to support the training and evaluation of quadruped navigation in realistic construction scenarios.
\end{itemize}

\section{Related Work}
\label{sec:Related Work}
\subsection{Robots implemented in the construction environment} 
Robots have been increasingly deployed in construction environments for a wide range of tasks, including material assembly and demolition, environmental inspection, process monitoring, site scanning, and material transportation. For example, Wang et al. \cite{HALDER2023105814} proposed an optimization model based on an extended flexible job shop scheduling problem (FJSSP) to support timber frame assembly. Tang et al. \cite{TANG2026106665} developed an inchworm-inspired climbing robot for inspecting steel structures on construction sites. Park et al. \cite{PARK2023104911} employed GraphNav to perform laser scanning for construction site mapping. Despite these advances, most existing robotic systems in construction rely on limited autonomy and are designed to follow predefined or fixed trajectories.

\begin{figure*}[!htb]
    \centering
    \includegraphics[width=0.95\textwidth]{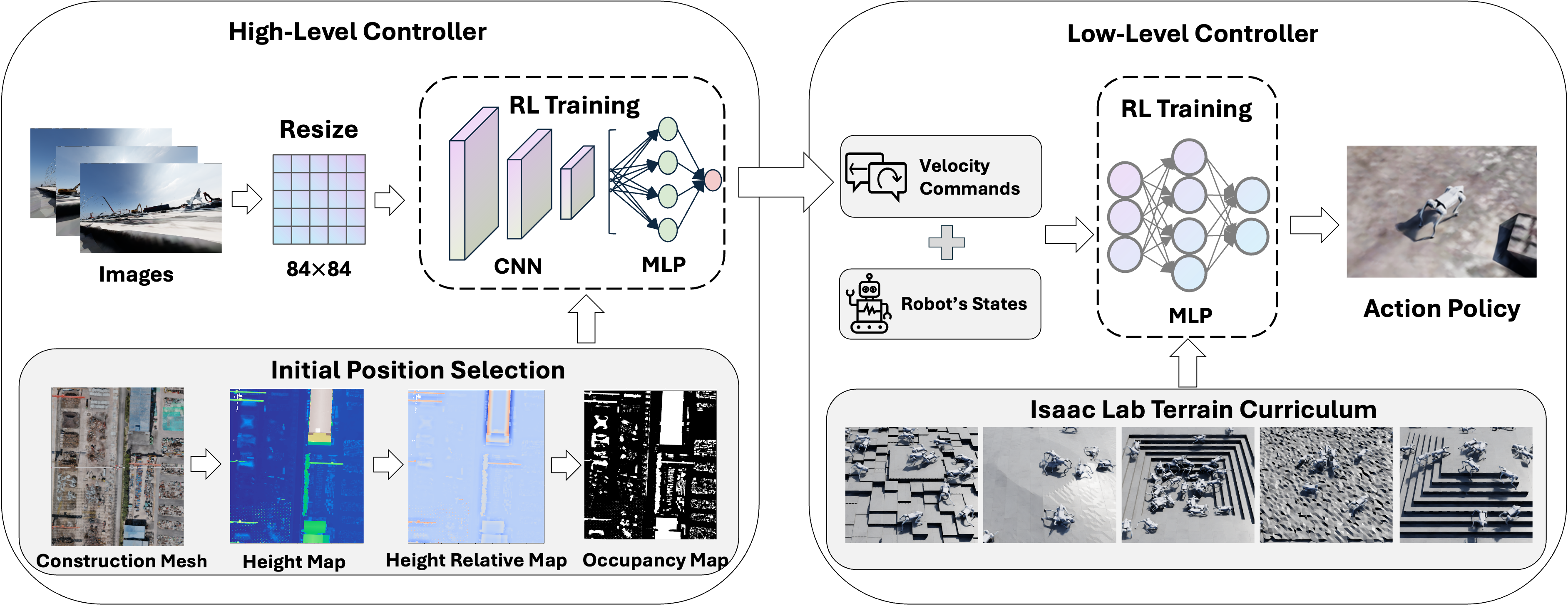}
    \caption{Overview of the proposed end-to-end navigation framework for a quadruped robot on construction sites. The framework was trained via a two-stage reinforcement learning process. In the first stage, a low-level controller with blind observations was trained using a simple multilayer perceptron, with a rough terrain curriculum applied during training. In the second stage, the pretrained low-level controller was used as the locomotion module, and a high-level controller was trained using only camera inputs with a CNN–MLP network architecture. In addition, an initial state selection method was designed to ensure safe and valid training in complex environments.}
    \label{fig_2}
\end{figure*}

\begin{figure}[!htb]
    \centering
    \includegraphics[width=0.45\textwidth]{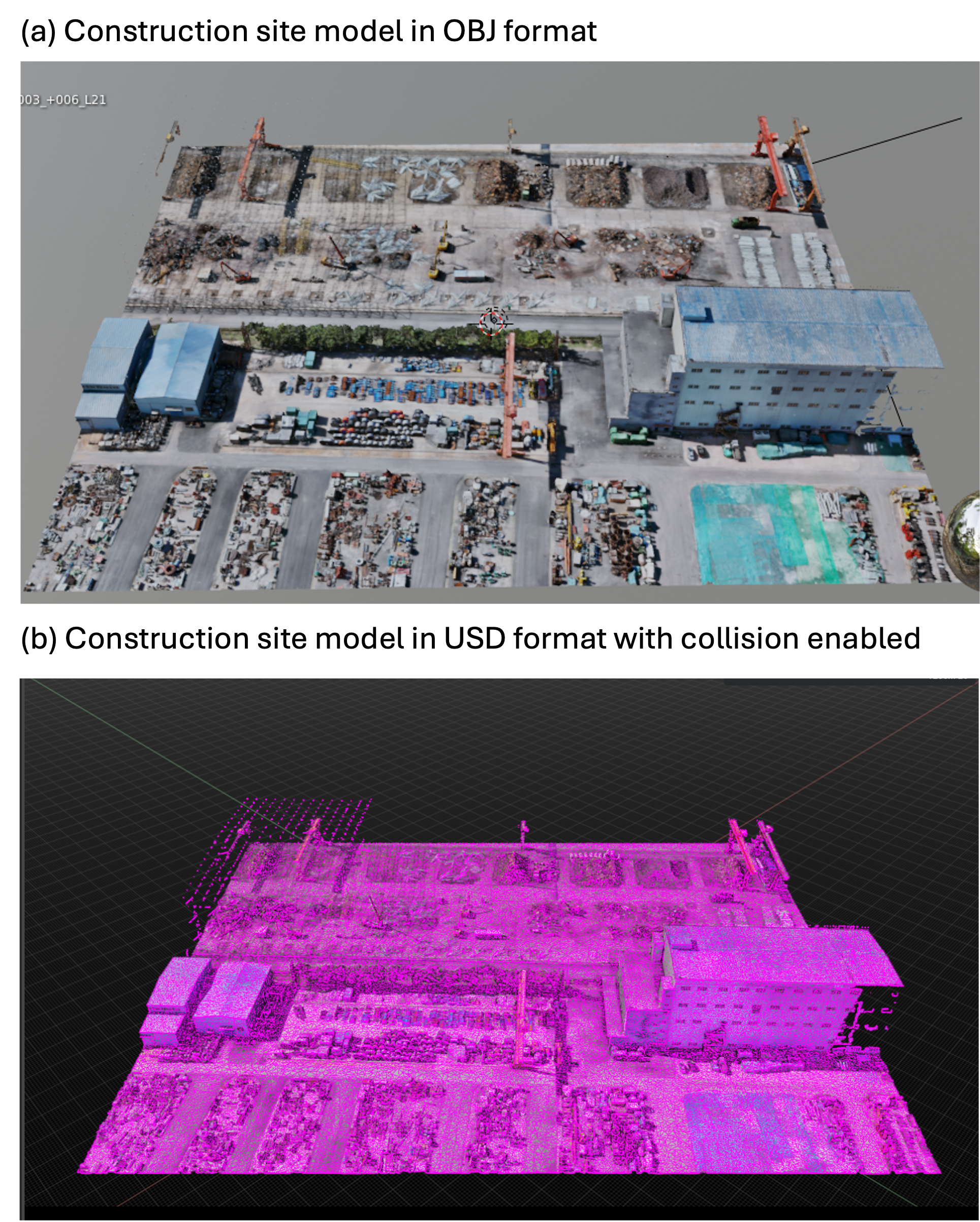}
    \caption{Construction site model used for dataset preparation. (a) 3D construction site model in OBJ format generated from aerial photogrammetry. (b) USD model with collision enabled after format conversion for physics simulation in Isaac Lab.}
    \label{fig_3}
\end{figure}

\subsection{Robot navigation in construction Environments}
Autonomous navigation in construction environments remains limited, particularly for mobile robots operating in complex and unstructured sites. For example, Halder et al. \cite{HALDER2023105814} reported that inspectors remotely operated quadruped robots to perform construction site inspection and monitoring tasks. Several studies have focused on designing semi-autonomous or autonomous navigation systems for construction environments. For instance, Hu et al. \cite{HU2025105949} constructed a semantic map using a revised RandLA-Net and KNN algorithm to help robots identify target regions in the environment. Chen et al. \cite{CHEN2025105930} fused multiple sensor inputs and utilized a 4D Building Information Model to generate navigation maps for robotic navigation. Tuomisto et al. \cite{TUOMISTO2026106571} proposed an automated inspection framework featuring adaptive BIM-driven navigation for a quadruped robot. Although these works demonstrate progress toward autonomous navigation in construction environments, most existing systems still rely on modular pipelines. They typically employ SLAM-based methods for localization and mapping, followed by conventional path planning algorithms to generate navigation trajectories.
\subsection{Learning based navigation}
Learning-based navigation has been widely studied, where reinforcement learning or imitation learning is used to train autonomous navigation policies in simulation, with several works demonstrating zero-shot transfer to real-world robots \cite{bono2024learning,11244111,10904341,doi:10.1061/9780784486443.063}. Learning-based approaches reduce reliance on manually designed modules by learning policies directly from data. For example, Bono et al. \cite{bono2024learning} trained a wheeled robot for end-to-end indoor navigation using reinforcement learning in the Habitat simulator. Wang et al. \cite{11244111} combined reinforcement learning and imitation learning to learn a general navigation policy for indoor environments, which was shown to transfer across robots of different sizes, including wheeled and quadruped platforms. Xu et al. \cite{10904341} applied reinforcement learning to train a safe flight policy for UAV in dynamic indoor environments. However, most existing learning-based navigation approaches are designed for relatively simple indoor environments and therefore lack the ability to capture the characteristics of real construction environments.

\begin{figure*}[!htb]
    \centering
    \includegraphics[width=0.95\textwidth]{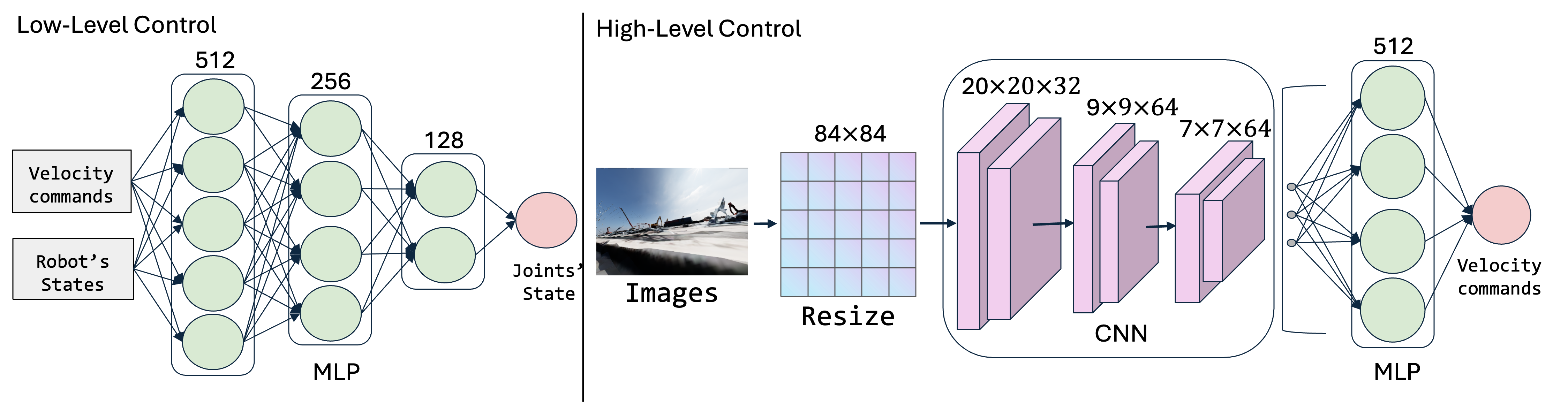}
    \caption{Network architectures of the low-level and high-level controllers.
The low-level controller adopted a multilayer perceptron (MLP) that took velocity commands and robot proprioceptive states as inputs and output desired joint positions. The high-level controller processed resized depth images through a convolutional neural network (CNN) followed by an MLP, and output velocity commands to guide the low-level controller.}
    \label{fig_4}
\end{figure*}

\begin{table*}[t]
\centering
\small
\caption{Reward terms used in the hierarchical control framework.}
\label{tab:1}
\renewcommand{\arraystretch}{0.8}
%\begin{tabular}{C{0.12\textwidth} L{0.43\textwidth} L{0.30\textwidth}}
\begin{tabular}{>{\centering\arraybackslash}m{0.12\textwidth} L{0.43\textwidth} L{0.30\textwidth}}
\toprule
\textbf{Reward} & \textbf{Expression} & \textbf{Explanation} \\
\midrule

\multirow[c]{3}{*}{$r_{\text{low}}$}
& $r_{\text{goal}}=\phi\!\left(v^{*}_{b,xy}-v_{b,xy}\right)+\phi\!\left(\omega^{*}_{b,z}-\omega_{b,z}\right)$
& Linear velocity and angular velocity tracking \\
& $r_{\text{posture}}=\displaystyle\sum_{f=0}^{4}\left(t_{\text{air},f}-0.5\right)-v_{b,z}^{2}-\left\lVert\omega_{b,xy}\right\rVert^{2}$
& Feet airtime reward, linear velocity penalty, and angular velocity penalty \\

& $r_{\text{control}}=-\left\lVert\tau_{j}\right\rVert^{2}-\left\lVert\ddot{q}_{j}\right\rVert^{2}-\left\lVert q^{*}_{j}\right\rVert^{2}$
& Torque penalty, joint acceleration penalty, and action rate penalty \\

\midrule

\multirow[c]{2}{*}{$r_{\text{high}}$}
& $r_{\text{goal}}=1-\tanh\!\left(\dfrac{\left\lVert\left(x^{*}_{b}-x_{b},\,y^{*}_{b}-y_{b}\right)\right\rVert}{\sigma}\right)$
& Position command tracking \\

& $r_{\text{fall}}=-n_{\text{collision}}-\theta_{z}$
& Illegal contact penalty and bad orientation penalty \\

\bottomrule
\end{tabular}
\end{table*}

\section{Method}
\label{sec:Method}
\subsection{Overview}

As illustrated in Fig. \ref{fig_2}, we proposed a perception-to-command  end-to-end navigation framework that enabled the quadruped robot to approach the goal and avoid obstacles in complex construction environments. The framework adopted a unified network to perform perception and planning jointly, and generated navigation policies directly from camera inputs. The framework was trained through a two-stage reinforcement learning process. In the first stage, a low-level controller was trained to enable the quadruped robot to maintain stable locomotion on uneven construction terrains under blind conditions. Terrain curriculum training was applied during this stage to gradually improve terrain adaptability. In the second stage, a high-level controller was trained to take image inputs and output velocity commands to guide the pretrained low-level controller, allowing the quadruped robot to perform goal-directed navigation and obstacle avoidance in complex construction environments. This stage was conducted in a simulation environment built from real construction data. To ensure that the robot's initial states were valid and safe during training, we designed a selection method that combined height maps and occupancy maps.
% \begin{figure*}[!htb]
%     \centering
%     \includegraphics[width=0.95\textwidth]{figure/Framework.png}
%     \caption{Overview of the proposed end-to-end navigation framework for a quadruped robot on construction sites. The framework was trained via a two-stage reinforcement learning process. In the first stage, a low-level controller with blind observations was trained using a simple multilayer perceptron, with a rough terrain curriculum applied during training. In the second stage, the pretrained low-level controller was used as the locomotion module, and a high-level controller was trained using only camera inputs with a CNN–MLP network architecture. In addition, an initial state selection method was designed to ensure safe and valid training in complex environments.}
%     \label{fig_2}
% \end{figure*}

\begin{figure*}[!htb]
    \centering
    \includegraphics[width=0.93\textwidth]{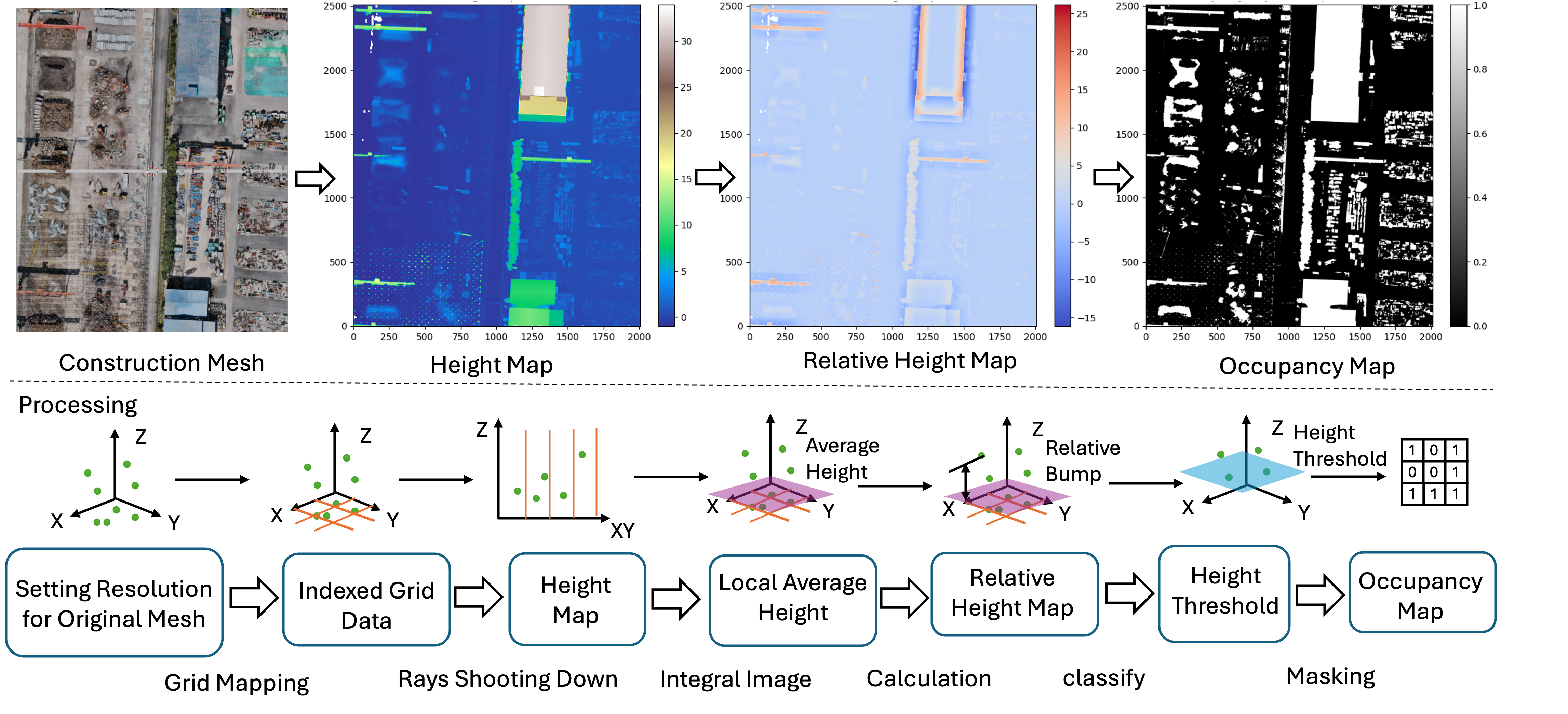}
    \caption{Height map and occupancy map generation for initial state selection. The pipeline includes grid mapping, ray casting, integral image computation, relative height estimation, thresholding, and masking to obtain traversable regions. The top row visualizes the construction mesh, height map, relative height map, and occupancy map.}
    \label{fig_5}
\end{figure*}

\subsection{Problem formulation}

Reinforcement learning problems are commonly formulated as a Markov Decision Process (MDP), whose objective is to learn a policy that enables an agent to make sequential decisions in an environment. At each time step $t$, the agent perceives the environment through an observation $o_t$, which determines the current state $s_t$, and selects an action $a_t$ according to a policy $\pi$. After executing the action, the environment transitions to the next state $s_{t+1}$ based on the transition probability $P(s_{t+1} \mid s_t, a_t)$ and provides a reward signal $r_t$ to evaluate the quality of the agent's behavior. The policy $\pi(a_t \mid s_t)$ characterizes the agent's action-selection strategy. The goal of reinforcement learning is to find an optimal policy $\pi^*$ that maximizes the expected cumulative discounted reward over future trajectories, where the discount factor $\gamma \in (0,1]$ balances the importance between immediate and long-term rewards. The optimal policy is formally defined in Eq. \ref{eq:1}.

\begin{equation}
\label{eq:1}
\pi^* = \arg\max_{\pi} \, \mathbb{E}_{\tau \sim \pi} \left[ \sum_{t=0}^{\infty} \gamma^t r_t \right]
\end{equation}

\subsection{Low-level controller}

The objective of the low-level controller was to learn a blind locomotion policy that could adapt to rough construction terrains. The observation space $o_t$ did not include any terrain features and consisted only of command inputs, gravity projection, body orientation, body velocity, joint positions, joint velocities, and joint target history. The action space $a_t$ was defined as the desired joint positions for all robot joints. The low-level reward $r_{\text{low}}$ consisted of three components, including a goal tracking term $r_{\text{goal}}$, a posture regularization term $r_{\text{posture}}$, and a control penalty term $r_{\text{control}}$, as summarized in Table \ref{tab:1}. The policy was trained using Proximal Policy Optimization (PPO) \cite{schulman2017proximal} with a rough terrain curriculum to gradually improve locomotion robustness across increasingly challenging terrains. The low-level policy network adopted a multilayer perceptron (MLP) architecture with three hidden layers of sizes 512, 256, and 128, as illustrated in Fig. \ref{fig_4}. This architecture has been shown to perform well in a range of locomotion tasks in prior work \cite{rudin2022learning}.

\subsection{High-level controller}
\subsubsection{Dataset preparation}

The construction site used in our study was generated through aerial photogrammetric 3D reconstruction. The imagery was captured using a DJI M3E drone at a real construction site. The reconstructed site covered approximately 200 m by 250 m and included roads, trees, buildings, construction equipment, cranes, excavators, and construction materials such as steel bars, cement, and bricks. We first used Bentley iTwin software to generate a 3D model in OBJ format and manually cleaned the model data, as shown in Fig. \ref{fig_3} (a). The model was then converted to USD format while preserving its textures, as shown in Fig. \ref{fig_3} (b). Collision properties were added to the model, and signed distance field (SDF) mesh colliders were used for physics simulation.

% \begin{figure}[!htb]
%     \centering
%     \includegraphics[width=0.48\textwidth]{figure/dataset.png}
%     \caption{Construction site model used for dataset preparation. (a) 3D construction site model in OBJ format generated from aerial photogrammetry. (b) USD model with collision enabled after format conversion for physics simulation in Isaac Lab.}
%     \label{fig_3}
% \end{figure}

\subsubsection{Training environment design.}
\textbf{Camera sensor.} Each quadruped robot was equipped with a camera sensor mounted above the robot's head with a forward-facing horizontal orientation. The camera resolution was set to 680 $\times$
 480, and the sensor output consisted of depth images only.

\textbf{Observation space \& Action space.} The observation space was defined as $o_t \in \mathbb{R}^{84 \times 84 \times 1}$. 
The observation was obtained by downsampling the original depth image of size $680 \times 480 \times 1$ to $84 \times 84 \times 1$ using nearest-neighbor interpolation to reduce computational cost. The action space was defined as $a_t$, representing the velocity commands provided to the low-level controller, as formulated in Eq. \ref{eq:2}.
\begin{equation}
\label{eq:2}
a_t = [v_{x}^t, v_{y}^t, \omega_{yaw}^t]
\end{equation}

\textbf{Commands \& Termination.} The velocity command was defined by a randomly sampled goal position within a local region centered at the robot, with the $x$ and $y$ coordinates uniformly sampled from the range $[-5, 5]$. The robot was trained to navigate toward the sampled goal. An episode was terminated when a collision force was detected at the robot base or when the maximum episode length was reached.

\textbf{Reward function \& Network.}
The high-level reward $r_{\text{high}}$ consisted of two components: a position command tracking reward $r_{\text{goal}}$ and a falling penalty $r_{\text{fall}}$. The reward $r_{\text{goal}}$ was designed using a multi-scale tanh-shaped formulation to provide both coarse guidance when the robot is far from the goal and fine-grained convergence as it approaches the target. This design encouraged efficient goal-directed navigation while maintaining stability near the goal. The penalty term $r_{\text{fall}}$ included a penalty for illegal contact forces detected at the robot base and a penalty based on the projection angle along the $z$-axis, which discouraged unstable orientations and falling behaviors.

The high-level policy network consisted of a convolutional (CNN) encoder followed by a MLP and was also trained using PPO. This CNN–MLP architecture is commonly used in vision-based reinforcement learning and robot navigation frameworks \cite{11244111}. The encoder contained three Conv2D layers with ReLU activations, using 32, 64, and 64 filters with kernel sizes of 8, 4, and 3 and strides of 4, 2, and 1. The extracted features were fed into a fully connected layer with 512 units and ELU activation to produce the final action outputs.

\subsubsection{Initial states selection}
In complex construction environments, randomly sampling robot initial states often led to invalid configurations, such as starting on obstacles, in non-traversable regions, or on areas with abrupt height changes, which could cause immediate collisions or falls. To address this issue, we proposed an initial state selection method based on height maps and occupancy maps, as shown in Fig. \ref{fig_5}. First, we generated a height map using a ray-casting approach. Then, an integral image was used to compute the local average height and obtain a relative height map. Lastly, an occupancy map was constructed by applying relative and absolute height thresholds. Initial robot states were then randomly sampled from traversable regions, and the corresponding ground height was used to set the robot's initial vertical position, ensuring safe and valid initialization.

\section{Experiment}
\label{sec:Experiment}
\subsection{Experiment setting}
\begin{figure}[!htb]
    \centering
    \includegraphics[width=0.43\textwidth]{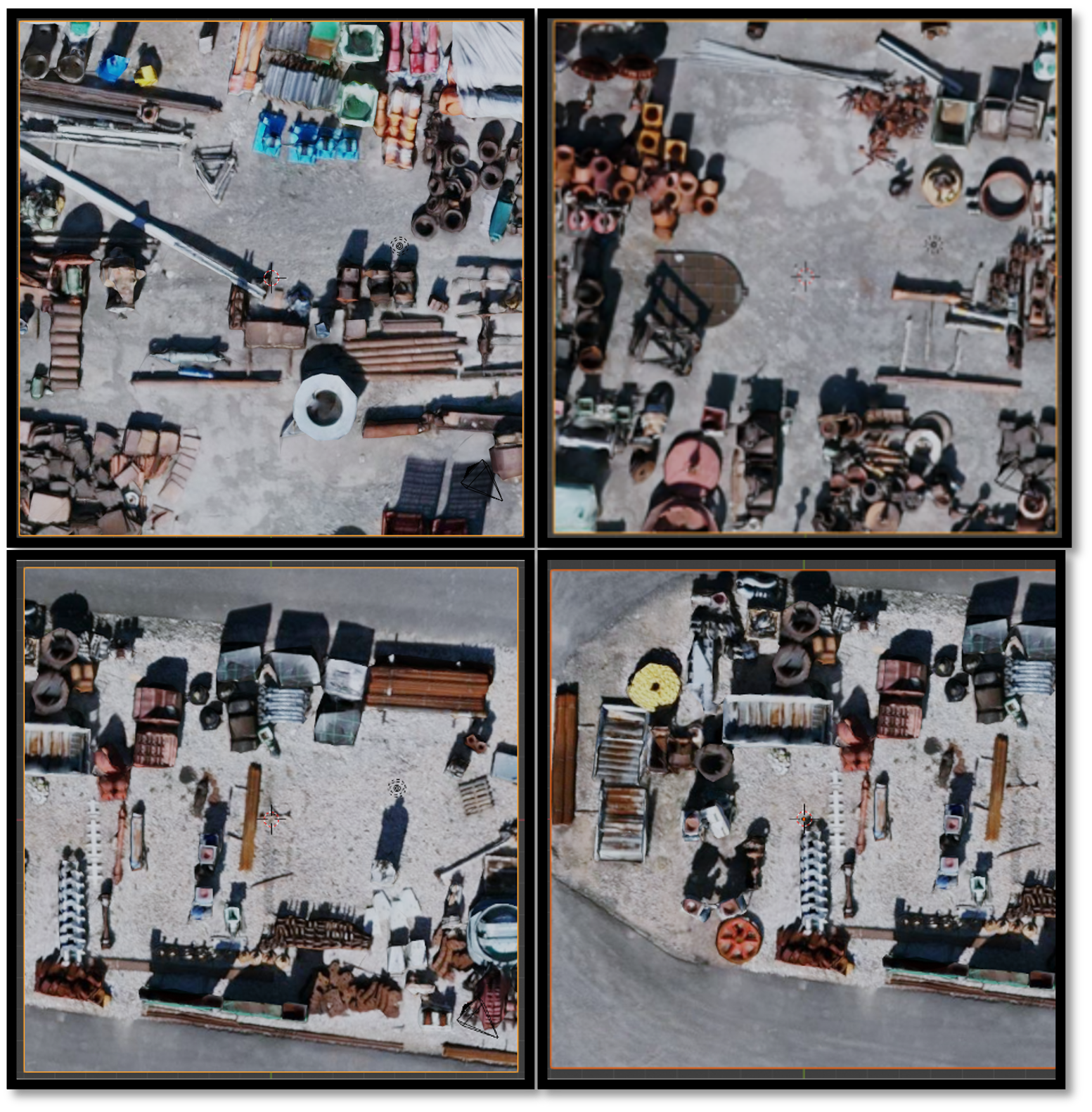}
    \caption{Four terrains were used for evaluation. Each terrain has a size of 16 $\times$ 16 m$^2$. The environments contain various construction objects (e.g., pipes, pallets, and stacked materials) that act as navigation obstacles. Each terrain was further processed to generate the corresponding height map and occupancy map for navigation evaluation.}
    \label{fig_6}
\end{figure}

Our experiments were conducted using the Unitree Go2 robot equipped with a head-mounted camera with a resolution of 680 $\times$ 480. All training and evaluation were performed in Isaac Lab on a single NVIDIA RTX 4090 GPU. The first-stage training used 4096 parallel environments and took approximately four hours, and the second-stage training used 32 parallel environments and took approximately twenty hours. The terrains were constructed from a 3D model rebuilt from real construction environment. The training terrain has a size of 200 $\times$ 250 m$^2$, and the evaluation environment consisted of four terrains of size 16 $\times$ 16 m$^2$, as illustrated in Fig. \ref{fig_6}. In the evaluation, the robot was reset a safe and valid initial states based on the height map and occupancy map. A goal was then randomly assigned around the robot, with the $x$ and $y$ coordinates in the range $[-5, 5]$ m. For each terrain, 50 navigation episodes were conducted, and the reported metrics represent the average performance across these episodes.

\begin{table}[t]
\centering
\small
\caption{Navigation performance comparison across different methods and ablation settings.}
\label{tab:2}

\setlength{\tabcolsep}{3.0pt}   
\renewcommand{\arraystretch}{1.0} 
\setlength{\extrarowheight}{4.5pt}
\begin{tabularx}{\linewidth}{l l X X X X X}
\toprule
\textbf{Metrics} & \textbf{Method} & \textbf{Avg.} & \textbf{T1} & \textbf{T2} & \textbf{T3} & \textbf{T4} \\
\midrule

\multirow{2}{*}{\textbf{SR (\%)}} 
& VP-Nav & 67.00 & 66.00 & 72.00 & 68.00 & 62.00 \\
& Ours w/o cur.& 61.00 & 60.00 & 62.00 & 58.00 & 64.00 \\
& Ours w/o ini.& 71.00 & 70.00  & 68.00 & 72.00 & 74.00 \\
& Ours   & \textbf{76.50} & \textbf{72.00} & \textbf{76.00} & \textbf{76.00} & \textbf{82.00} \\
\midrule

\multirow{2}{*}{\textbf{AT (s)}} 
& VP-Nav & 15.23 & \textbf{14.07} & \textbf{12.45} & 15.30 & 19.10 \\
& Ours w/o cur.& \textbf{14.03} & 14.52 & 13.56 & 14.27 & \textbf{13.80} \\
& Ours w/o ini.& 14.43 & 14.77 & 14.50 & \textbf{14.19} & 14.25 \\
& Ours   & 14.16 & 14.60 & 13.05 & 15.00 & 14.00 \\
\midrule

\multirow{2}{*}{\textbf{AEC (K)}} 
& VP-Nav & \textbf{82.53} & 149.84 & \textbf{52.71} & \textbf{58.11} & \textbf{69.44} \\
& Ours w/o cur.& 99.80 & 121.20 & 95.48 & 92.35 & 90.18 \\
& Ours w/o ini.&  99.51 & 116.38 & 94.89 & 98.55 & 88.21 \\
& Ours   & 90.23 & \textbf{105.81} & 93.62 & 88.23 & 73.27 \\
\bottomrule
\end{tabularx}
\end{table}
\subsection{Baseline and metrics} 
We compared our method with VP-Nav \cite{9857409}, a modular navigation system based on open-sourced implementation from Intel RealSense localization and mapping with cost map based planning. In addition, we conducted two ablation studies to evaluate the contribution of key components: without curriculum learning and without initial state selection. In the ablation without curriculum learning, the low-level controller was trained on flat terrain. In the ablation without initial state selection, random initial states were used. Performance was evaluated using three metrics: 1) \textbf{Success Rate (SR)}: the percentage of episodes in which the robot reached the goal within 0.5~m without base collision.  2) \textbf{Average Time (AT)}: the average time required to reach the goal, computed over episodes in which both methods successfully completed the task.  3) \textbf{Average Energy Consumption (AEC)}: the average energy consumption computed over episodes in which both methods successfully reached the goal.

\subsection{Results}
Table \ref{tab:2} reports the performance comparison between VP-Nav and our method across four evaluation terrains. Our method achieved a higher Success Rate on all terrains, improving the average SR from 67.00\% to 76.50\%. In particular, substantial gains were observed on T4, where the SR reached 82.00\%, indicating stronger robustness in more challenging environments. In terms of Average Time, our method achieved comparable or slightly better performance than VP-Nav, with a lower average AT of 14.16s. For Average Energy Consumption, our method exhibited higher energy usage compared to VP-Nav in most cases. In future work, we plan to incorporate an explicit energy penalty into the reward function to further improve energy efficiency.

\section{Discussion}
\label{sec:discussion}
\textbf{Conclusion.} In this work, we proposed a perception-to-command  end-to-end learning-based navigation framework for quadruped robots in complex construction environments. The framework employed a two-stage reinforcement learning strategy, where a blind low-level controller learned robust locomotion on rough terrain, and a vision-based high-level controller enabled goal-directed navigation using only camera inputs. To support stable training in large-scale construction scenes, we introduced an initial state selection method based on height maps and occupancy maps. Experimental results in realistic simulation environments demonstrated that the proposed approach achieved higher navigation success rates than a modular navigation system baseline, highlighting the potential of end-to-end learning-based navigation for complex construction environments.

\textbf{Limitation.} A limitation of the proposed framework is its higher energy consumption compared to the baseline, as reflected in the experimental results. This is primarily due to the fact that energy efficiency was not explicitly considered in the training process, and addressing this aspect will be an important direction for future optimization. Another important aspect is that the current task settings involve relatively short-range goal distances, and future work will explore incorporating additional information to improve the robot’s understanding of the goal direction and enable longer-range navigation.

\textbf{Future work.} In addition, future work should consider dynamic factors in construction environments, such as pedestrians and moving construction vehicles. Future work will also consider introducing dynamic elements during training to enable the robot to learn dynamic obstacle avoidance. Considering that experiments on active construction sites are challenging due to safety regulations and restricted access, we plan to construct a controlled construction-like environment to facilitate real-world deployment and evaluation of the robot. %In addition, the generalization of the learned policy across different mobile robot platforms remains an important direction. Several recent studies \cite{11244111,liu2025compass} have explored policy distillation to achieve more general and transferable policies, which we plan to investigate in future work.

\bibliography{ISARC}

@misc{agc2025workforce,
  author       = {{Associated General Contractors of America and NCCER}},
  title        = {New Survey Finds Construction Workforce Shortages Are Leading Cause Of Project Delays As Immigration Enforcement Affects Nearly 1/3 Of Firms},
  year         = {2025},
  howpublished = {\url{https://news.agc.org/workforce-development/workforce-shortages-delay-projects/}},
  note         = {Accessed: 2026-01-13},
  institution  = {Associated General Contractors of America (AGC)},
  month        = aug,
}

@article{TANG2026106665,
title = {Inchworm-inspired climbing robot for steel structures with three bionic operating modes},
journal = {Automation in Construction},
volume = {181},
pages = {106665},
year = {2026},
issn = {0926-5805},
doi = {https://doi.org/10.1016/j.autcon.2025.106665},

author = {Yidong Tang and Changyong Liu and Xuefeng Ma and Limao Zhang and Jiaqi Wang}
}

@article{TUOMISTO2026106571,
title = {Automating on-site object inspection with a quadruped robot and BIM},
journal = {Automation in Construction},
volume = {181},
pages = {106571},
year = {2026},
issn = {0926-5805},
doi = {https://doi.org/10.1016/j.autcon.2025.106571},

author = {Jaakko Tuomisto and Yuan Zheng and Inshu Chauhan and Olli Seppänen and Joni Pajarinen}
}

@article{PARK2023104911,
title = {BIM-based scan planning for scanning with a quadruped walking robot},
journal = {Automation in Construction},
volume = {152},
pages = {104911},
year = {2023},
issn = {0926-5805},
doi = {https://doi.org/10.1016/j.autcon.2023.104911},

author = {Sangyoon Park and Sanghyun Yoon and Sungha Ju and Joon Heo}
}

@article{HALDER2023105814,
title = {Construction inspection \& monitoring with quadruped robots in future human-robot teaming: A preliminary study},
journal = {Journal of Building Engineering},
volume = {65},
pages = {105814},
year = {2023},
issn = {2352-7102},
doi = {https://doi.org/10.1016/j.jobe.2022.105814},

author = {Srijeet Halder and Kereshmeh Afsari and Erin Chiou and Rafael Patrick and Kaveh Akbari Hamed}
}

@article{CHEN2025105930,
title = {Automated reality capture for indoor inspection using BIM and a multi-sensor quadruped robot},
journal = {Automation in Construction},
volume = {170},
pages = {105930},
year = {2025},
issn = {0926-5805},
doi = {https://doi.org/10.1016/j.autcon.2024.105930},
author = {Zhengyi Chen and Changhao Song and Boyu Wang and Xingyu Tao and Xiao Zhang and Fangzhou Lin and Jack C.P. Cheng}
}

@article{HU2025105949,
title = {Semantic navigation for automated robotic inspection and indoor environment quality monitoring},
journal = {Automation in Construction},
volume = {170},
pages = {105949},
year = {2025},
issn = {0926-5805},
doi = {https://doi.org/10.1016/j.autcon.2024.105949},

author = {Difeng Hu and Vincent J.L. Gan}
}

@inproceedings{bono2024learning,
  title={Learning to navigate efficiently and precisely in real environments},
  author={Bono, Guillaume and Poirier, Herv{\'e} and Antsfeld, Leonid and Monaci, Gianluca and Chidlovskii, Boris and Wolf, Christian},
  booktitle={Proceedings of the IEEE/CVF Conference on Computer Vision and Pattern Recognition},
  pages={17837--17846},
  year={2024}
}

@ARTICLE{11244111,
  author={Wang, Haitong and Tan, Aaron Hao and Fung, Angus and Nejat, Goldie},
  journal={IEEE Robotics and Automation Letters}, 
  title={X-Nav: Learning End-to-End Cross-Embodiment Navigation for Mobile Robots}, 
  year={2026},
  volume={11},
  number={1},
  pages={698-705},
  doi={10.1109/LRA.2025.3632119}}

@ARTICLE{10904341,
  author={Xu, Zhefan and Han, Xinming and Shen, Haoyu and Jin, Hanyu and Shimada, Kenji},
  journal={IEEE Robotics and Automation Letters}, 
  title={NavRL: Learning Safe Flight in Dynamic Environments}, 
  year={2025},
  volume={10},
  number={4},
  pages={3668-3675},
  doi={10.1109/LRA.2025.3546069}}

@InProceedings{10.1007/978-981-15-9460-1_18,
author="Gehring, C.
and Fankhauser, P.
and Isler, L.
and Diethelm, R.
and Bachmann, S.
and Potz, M.
and Gerstenberg, L.
and Hutter, M.",
editor="Ishigami, Genya
and Yoshida, Kazuya",
title="ANYmal in the Field: Solving Industrial Inspection of an Offshore HVDC Platform with a Quadrupedal Robot",
booktitle="Field and Service Robotics",
year="2021",
publisher="Springer Singapore",
address="Singapore",
pages="247--260",
isbn="978-981-15-9460-1"
}

@article{DUBALLET201941,
title = {Space Truss Masonry Walls With Robotic Mortar Extrusion},
journal = {Structures},
volume = {18},
pages = {41-47},
year = {2019},
note = {Advanced Manufacturing and Materials for Innovative Structural Design},
issn = {2352-0124},
doi = {https://doi.org/10.1016/j.istruc.2018.11.003},

author = {R. Duballet and O. Baverel and J. Dirrenberger}
}

@article{YANG2026106669,
title = {Assembly sequence planning method for robotic timber wall prefabrication},
journal = {Automation in Construction},
volume = {181},
pages = {106669},
year = {2026},
issn = {0926-5805},
doi = {https://doi.org/10.1016/j.autcon.2025.106669},

author = {Cheng-Hsuan Yang and Liang-Ting Tsai and Yuxiang Chen and Shih-Chung Kang}
}

@article{WANG2025103645,
title = {Robot pose optimization based on spectral clustering guided MOSSA considering the flexibility of robot structure and mounting base},
journal = {Advanced Engineering Informatics},
volume = {68},
pages = {103645},
year = {2025},
issn = {1474-0346},
doi = {https://doi.org/10.1016/j.aei.2025.103645},
author = {Zhiqi Wang and Dong Gao and Junran Liang and Yong Lu and Fenglei Wang and Shoudong Ma and Zhipeng Jiang and Kenan Deng}
}

@inproceedings{wang2017stereo,
  title={Stereo DSO: Large-scale direct sparse visual odometry with stereo cameras},
  author={Wang, Rui and Schworer, Martin and Cremers, Daniel},
  booktitle={Proceedings of the IEEE international conference on computer vision},
  pages={3903--3911},
  year={2017}
}

@inproceedings{10.1109/ICRA46639.2022.9812347,
author = {Zhang, Sen and Zhang, Jing and Tao, Dacheng},
title = {Towards Scale Consistent Monocular Visual Odometry by Learning from the Virtual World},
year = {2022},
publisher = {IEEE Press},
doi = {10.1109/ICRA46639.2022.9812347},
booktitle = {2022 International Conference on Robotics and Automation (ICRA)},
pages = {5601–5607},
numpages = {7},
location = {Philadelphia, PA, USA}
}

@article{Matsuki:Murai:etal:CVPR2024,
  title={{G}aussian {S}platting {SLAM}},
  author={Hidenobu Matsuki and Riku Murai and Paul H. J. Kelly and Andrew J. Davison},
  booktitle={Proceedings of the IEEE/CVF Conference on Computer Vision and Pattern Recognition},
  year={2024}
}

@article{schulman2017proximal,
  title={Proximal policy optimization algorithms},
  author={Schulman, John and Wolski, Filip and Dhariwal, Prafulla and Radford, Alec and Klimov, Oleg},
  journal={arXiv preprint arXiv:1707.06347},
  year={2017}
}

@INPROCEEDINGS{9857409,
  author={Fu, Zipeng and Kumar, Ashish and Agarwal, Ananye and Qi, Haozhi and Malik, Jitendra and Pathak, Deepak},
  booktitle={2022 IEEE/CVF Conference on Computer Vision and Pattern Recognition Workshops (CVPRW)}, 
  title={Coupling Vision and Proprioception for Navigation of Legged Robots}, 
  year={2022},
  volume={},
  number={},
  pages={4620-4630},
  doi={10.1109/CVPRW56347.2022.00508}}

@article{yin5907605navigation,
  title={A Navigation System to Improve Quadruped Robot’s Autonomous Path Planning and Locomotion on Outdoor Construction Sites},
  author={Yin, Qi and Liu, Ziming and Chen, Meida and Ye, Yang and Du, Jing and Shi, Yangming},
  journal={Available at SSRN 5907605}
}

@inproceedings{rudin2022learning,
  title={Learning to walk in minutes using massively parallel deep reinforcement learning},
  author={Rudin, Nikita and Hoeller, David and Reist, Philipp and Hutter, Marco},
  booktitle={Conference on robot learning},
  pages={91--100},
  year={2022},
  organization={PMLR}
}

@inbook{doi:10.1061/9780784486443.063,
author = {Qi Yin  and Yang Ye  and Meida Chen  and Yangming Shi },
title = {A Teacher–Student Learning Approach to Improve Quadruped Robots’ Autonomous Locomotion and Obstacle Avoidance on Construction Sites},
booktitle = {Computing in Civil Engineering 2025},
chapter = {},
pages = {572-581},
doi = {10.1061/9780784486443.063},
URL = {https://ascelibrary.org/doi/abs/10.1061/9780784486443.063},
eprint = {https://ascelibrary.org/doi/pdf/10.1061/9780784486443.063}
}

\end{document}